\documentclass[11pt]{article}
\usepackage[letterpaper,margin=1in]{geometry}
\usepackage{graphicx}
\usepackage{booktabs}
\usepackage{array}
\usepackage{hyperref}
\usepackage{xcolor}
\hypersetup{colorlinks=true,linkcolor=blue,citecolor=blue,urlcolor=blue,
  pdftitle={Agreement Where It Counts: LLM Judge Validity at the Decision Boundary},
  pdfauthor={Vignesh Balaji and Melvin Smith Sam Bruce}}
\title{Agreement Where It Counts: LLM Judge Validity at the Decision Boundary}
\author{Vignesh Balaji\thanks{Equal contribution. Both authors are employed at Meta. This work was done independently, without Meta data, compute, or resources, and does not represent the views of Meta.}\\
\small Independent Researcher\\
\small bv1494@gmail.com
\and
Melvin Smith Sam Bruce\thanks{Equal contribution. See first footnote.}\\
\small Independent Researcher\\
\small melvinsmithsms@gmail.com}
\date{}
\begin{document}
\maketitle

\begin{abstract}
LLM judges are often validated using aggregate agreement with human ratings and then used to make preference or pass/fail decisions. We ask whether aggregate agreement characterizes performance near the decision boundary. Across six judges and two public datasets, MT-Bench and HelpSteer2, agreement is consistently lower on close calls defined before judge execution: by 47--51 percentage points on MT-Bench and 12--15 points on HelpSteer2. Much of the MT-Bench gap reflects tie handling. Explicit judge ties have 83--93\% precision but only 9--14\% recall against aggregated human tie labels. Among items with at least three human votes, the agreement gap remains 12--18 points when both human and judge ties are excluded. On HelpSteer2, judges assign lower scores than humans, yet a gap of 11--17 points remains after held-out threshold calibration. AUC is 0.58--0.62 for adjacent human scores 2 versus 3, compared with 0.83--0.87 for clear cases. These findings show that aggregate agreement should be accompanied by boundary-specific diagnostics and error analysis when validating LLM judges for preference or pass/fail decisions.
\end{abstract}

\section{Introduction}
Teams often validate an LLM judge against human labels before using it to compare responses or make pass/fail decisions. An aggregate agreement score averages across examples of varying difficulty. A judge can agree with humans frequently on clear cases while agreeing much less often on borderline cases, where preferences are ambiguous or ratings sit next to a decision cutoff. If those decisions matter to an application, aggregate agreement alone does not describe its reliability.

We make that gap concrete. Six current judges (gpt-oss-120b, Claude Haiku 5.5, Claude Sonnet 5.5, gpt-6.2-sol, gpt-6-luna, DeepSeek v4.1-flash) judge the same public items humans already labeled: 1,814 MT-Bench pairwise items and 1,038 HelpSteer2 validation items. We split each task into close calls and easy items with rules written down and committed before any judge ran. Three questions:
\begin{itemize}
\item \textbf{RQ1. How much worse is agreement near the decision boundary?} Agreement drops 47--51 points on MT-Bench and 12--15 points on HelpSteer2 for every judge.
\item \textbf{RQ2. How do judges handle ties?} We distinguish explicit human ties from labels induced by disagreement, and explicit judge ties from inconsistent verdicts.
\item \textbf{RQ3. Does grading strictness account for the boundary gap?} We examine score shifts, asymmetric errors, held-out threshold calibration and discrimination independent of the chosen threshold.
\item The initial boundary comparisons were specified before judge execution. Tie decomposition, calibration and additional robustness analyses are exploratory.
\end{itemize}

This is an observation paper: we measure and describe, rather than propose a new judge or correction method. Our contributions are boundary-specific agreement estimates across six judges and two tasks, a decomposition of pairwise tie behavior, and an analysis of grading strictness and discrimination near a fixed cutoff.

\section{Related work}
\textbf{LLM-as-a-judge validation.} Zheng et al. (2023) reported GPT-4 agreement with humans of approximately 66\% including ties and 85\% excluding ties on MT-Bench. Our sanity check reproduces 66.2\% and 85.6\%. These aggregate measures provide useful reference points but do not characterize agreement within different difficulty bands.

\textbf{What aggregate agreement hides.} Tan et al. (2025, JudgeBench) evaluate judges on difficult comparisons. Our analysis complements this approach by partitioning existing human-labeled datasets according to proximity to a preference or acceptance boundary rather than constructing a new hard benchmark.

\textbf{Panels and shared mistakes.} Kohli (2026) examines correlated errors in judge panels, highlighting limitations of aggregating multiple evaluations.

\textbf{Measurement and calibration.} Lyu and Thompson (2026) examine the consequences of scale mismatch in automated evaluation. Dorner, Nastl, and Hardt (2025) study limits to scalable evaluation. Our work characterizes agreement and error asymmetry near decision boundaries without proposing a correction algorithm.

Concurrent work by Bruce and Balaji (2026), \textit{Peer Check: When a Second Model Beats Self-Assessed Confidence in Binary LLM Classifiers}, studies a related judge reliability question.

Our focus is the relationship between boundary-specific agreement, tie behavior and grading thresholds on the same public evaluation data.

\section{Setup}
\textbf{Datasets (public only).} MT-Bench human judgments: 3,355 votes pooled into 1,814 items (each item run in both orders, A/B and B/A). HelpSteer2 validation: 1,038 items with 0-4 helpfulness scores; the gate is pass = helpfulness $\geq$ 3.

\textbf{Close-call rules (fixed before judge execution).} MT-Bench close calls have an aggregated human tie label or non-unanimous human votes (682 items, 38\%); other items are the easy band, including single-vote decisive items. Human labels use a strict majority, with no majority mapped to tie. HelpSteer2 close calls have released helpfulness scores of 2 or 3 (435 items). A second cutoff ($\geq$ 2) is evaluated in Appendix A.

\textbf{Judges.} Six models, same prompt for every judge: gpt-oss-120b, Claude Haiku 5.5, Claude Sonnet 5.5, gpt-6.2-sol, gpt-6-luna, DeepSeek v4.1-flash. MT-Bench uses the published pairwise judge prompt; HelpSteer2 uses a 0-4 helpfulness rubric prompt. Pairwise items run in both orders; if the verdict flips between orders it counts as a tie. Every response is cached to disk, so nothing is paid for twice. Total spend: \$28.13 (OpenAI + Anthropic) and \$7.46 (OpenRouter), including a repeat run (Appendix F).

\textbf{Metrics.} We report agreement with human reference labels, Cohen's kappa, and threshold-independent AUC for HelpSteer2. Agreement gaps use 95\% percentile intervals from 10,000 cluster-bootstrap resamples of whole MT-Bench questions or HelpSteer2 prompts. Human agreement is a reference point, not a performance ceiling.

\textbf{Experimental constraints.} Both datasets are public and may overlap model training data. Anthropic and OpenAI judges use vendor-default sampling; repeat-run stability is reported in Appendix F. Model versions and prices reflect November 26, 2026. DeepSeek has 39 unanswered MT-Bench order-level calls across 31 items; shared-item comparisons use the 1,783 complete items.

\section{RQ1: the boundary gap}
\begin{table}[ht]
\centering\small
\caption{Agreement with humans, overall vs close calls vs easy items.}
\resizebox{\textwidth}{!}{
\begin{tabular}{lcccccccc}
\toprule
 & \multicolumn{4}{c}{MT-Bench} & \multicolumn{4}{c}{HelpSteer2 gate} \\
Judge & overall & close & easy & gap [95\% CI] & overall & close & easy & gap [95\% CI] \\
\midrule
gpt-oss-120b & 64.4\% & 34.2\% & 82.7\% & 48.5 [42.9, 53.9] & 67.3\% & 58.9\% & 73.5\% & 14.6 [8.9, 20.4] \\
Claude Haiku 5.5 & 65.8\% & 36.4\% & 83.5\% & 47.1 [41.2, 52.7] & 54.5\% & 46.9\% & 60.0\% & 13.1 [6.9, 19.3] \\
Claude Sonnet 5.5 & 66.9\% & 35.6\% & 85.7\% & 50.1 [45.2, 55.0] & 48.0\% & 40.8\% & 53.3\% & 12.5 [6.1, 18.7] \\
gpt-6.2-sol & 61.6\% & 29.9\% & 80.7\% & 50.8 [45.9, 55.6] & 57.9\% & 49.0\% & 64.3\% & 15.3 [9.1, 21.5] \\
gpt-6-luna & 61.6\% & 31.8\% & 79.6\% & 47.8 [42.7, 52.8] & 54.6\% & 46.4\% & 60.5\% & 14.1 [7.8, 20.4] \\
DeepSeek v4.1-flash & 66.1\% & 35.2\% & 84.5\% & 49.3 [44.3, 54.3] & 59.7\% & 52.2\% & 65.2\% & 12.9 [6.7, 19.1] \\
\bottomrule
\end{tabular}}
\end{table}

Every judge shows lower agreement on close calls in both tasks, with all gap intervals excluding zero. The best overall MT-Bench judge (Sonnet, 66.9\%) has a 50.1-point gap, while the best overall HelpSteer2 judge (gpt-oss, 67.3\%) has a 14.6-point gap. Aggregate agreement alone does not quantify agreement on borderline items.

Figure 1 plots agreement against distance from the reference boundary: MT-Bench uses the absolute human vote margin normalized by vote count; HelpSteer2 uses distance of the released human score from 2.5. Agreement generally increases with distance across the observed discrete bands. The plots describe these bands rather than establish a continuous functional relationship.

\begin{figure}[ht]
\centering
\includegraphics[width=\textwidth]{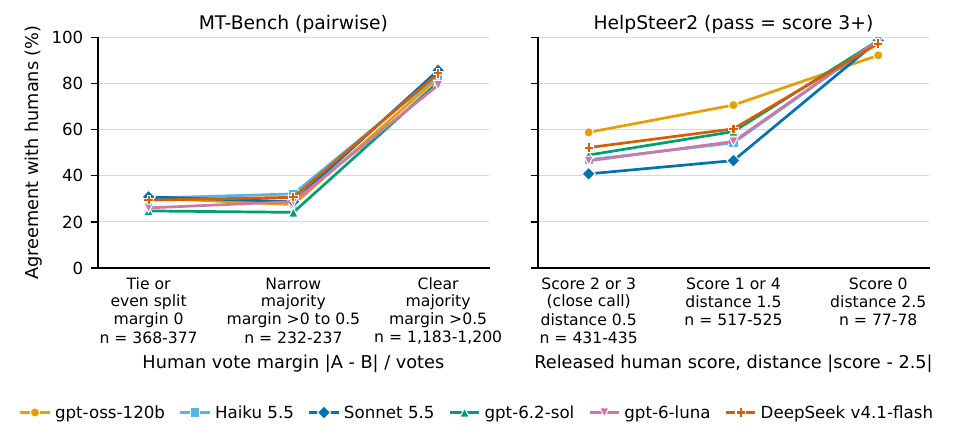}
\caption{Agreement with human labels by distance from the preference or acceptance boundary.}
\end{figure}

The MT-Bench easy band includes 647 single-vote decisive items, for which unanimity does not establish inter-annotator consensus. In an exploratory robustness analysis, we therefore restrict both bands to items with multiple votes.

Most of the 47--51-point MT-Bench gap reflects ties. Excluding human-tie items and judge-tie verdicts gives a conditional gap of 4.9--9.2 points on all items, 10.7--15.5 points on items with at least two votes, and 12.3--18.1 points on items with at least three votes. All six intervals exclude zero in the latter two subsets, versus two of six in the full non-tie analysis. The three-vote analysis includes 163 easy items before judge-specific exclusions and approximately 105--113 decisive close items per judge. These estimates condition on judges making decisive predictions; vote count may also reflect selection effects. HelpSteer2 provides a complementary binary-gate comparison without a tie category.

\subsection{RQ2 and RQ3: Tie avoidance and grading strictness}
The tie, strictness and calibration analyses were added on November 27, and the tie decomposition and vote-count robustness analyses on November 30, after the original frozen plan. These analyses are exploratory; definitions for the November 30 revision were committed before computing its results (27a1f82).

\textbf{Tie avoidance.} Of 561 aggregated human tie labels (30.9\%), 296 are unanimous explicit ties (206 with one vote), 51 are strict-majority explicit ties, and 214 arise from the no-majority rule. Judges explicitly call ties on only 4.3--6.8\% of individual calls. Requiring both presentation orders to declare a tie gives precision of 83--93\% but recall of 9--14\% against aggregated human tie labels. On unanimous explicit human-tie items, both-order explicit judge ties occur on only 14--22\% of items; on rule-induced ties, the rate is 2--4\%. Counting inconsistent orders as ties raises recall to 21--28\% and F1 to 0.31--0.39. These results indicate conservative tie declaration under the tested prompt, rather than establishing that judges cannot recognize equivalence. A narrower indifference threshold, prompting or training-related preferences are possible explanations, not mechanisms identified by this study.

\textbf{Grading strictness.} Every judge assigns lower HelpSteer2 scores on average (1.78--2.47 versus 2.89 for human labels). At the fixed pass threshold of 3, judges agree on 85--99\% of clearly unhelpful responses (scores 0--1), but pass only 35--68\% of responses rated 4. Sonnet passes 21.5\% of human-score-3 responses and 35.2\% of human-score-4 responses. The asymmetry indicates that false rejection of human-rated acceptable responses is an important component of disagreement.

Strictness does not explain the close-call gap. To check, we gave each judge its own pass line, chosen on a small calibration set: 2,000 random splits, 100 calibration items each (split by prompt), pick the judge cutoff with the best Cohen's kappa, score the rest against the human line (pass = 3+). Most splits pick a judge line of 2. Kappa roughly doubles for the strictest judges (Sonnet 0.16 to 0.38 in-sample at a line of 2). Two cautions. First, raw gate agreement after calibration (71-73\%) is about the same as a judge that passes everything (71.7\%, since 72\% of items pass), so raw agreement is a weak metric on this task and kappa is the better one. Second, the close-call gap does not close: on held-out items it is 11.2-17.3 points (close 62-66\% vs easy 77-80\%).

\textbf{Threshold-independent discrimination.} AUC measures the probability of assigning a higher score to a randomly selected higher-rated response, with score ties weighted by one half. It is invariant to a uniform score shift. Across judges, AUC is 0.832--0.868 for released human scores 0--1 versus 4, and 0.579--0.618 for scores 2 versus 3. The difference is 0.24--0.28; all six prompt-clustered 95\% intervals for the difference exclude zero. These results show lower discrimination between adjacent reference scores even without fixing a judge pass threshold. They do not establish a judge-specific reasoning deficit, since adjacent human ratings are also uncertain.

\begin{table}[ht]
\centering\small
\caption{HelpSteer2: grading strictness, discrimination and held-out calibration gap.}
\resizebox{\textwidth}{!}{
\begin{tabular}{lcccccc}
\toprule
Judge & Mean score & AUC easy & AUC close & kappa, line 3 & kappa, line 2 & Held-out gap \\
 & (human 2.89) & (0-1 vs 4) & (2 vs 3) & & & after calibration \\
\midrule
gpt-oss-120b & 2.47 & 0.867 & 0.607 & 0.332 & 0.391 & 16.0 \\
Claude Haiku 5.5 & 2.05 & 0.832 & 0.584 & 0.213 & 0.350 & 12.7 \\
Claude Sonnet 5.5 & 1.78 & 0.856 & 0.618 & 0.160 & 0.378 & 11.2 \\
gpt-6.2-sol & 2.04 & 0.863 & 0.586 & 0.245 & 0.381 & 14.6 \\
gpt-6-luna & 1.99 & 0.860 & 0.579 & 0.217 & 0.362 & 17.3 \\
DeepSeek v4.1-flash & 2.11 & 0.861 & 0.593 & 0.269 & 0.350 & 14.4 \\
\bottomrule
\end{tabular}}
\end{table}

Together, these results show two distinct decision behaviors: conservative tie declaration in pairwise evaluation and lower scoring in absolute evaluation. Threshold calibration does not eliminate the observed boundary gap. The findings support reporting boundary-specific agreement, tie precision and recall, and error asymmetry alongside aggregate agreement.

\section{Limitations}
\begin{itemize}
\item Both MT-Bench and HelpSteer2 are public datasets and may overlap model training data; neither is a fresh benchmark.
\item The HelpSteer2 band depends on the cutoff; the second cutoff ($\geq$ 2) is in the appendix.
\item Anthropic/OpenAI judges run at vendor-default sampling; a repeat run on a subset (Appendix F) agreed with the first run 87-93\% of the time on MT-Bench and 92-97\% on the HelpSteer2 gate.
\item Order inconsistency occurs on 6.3--10.5\% of items. The main analysis maps disagreement across orders to a tie, while the tie decomposition distinguishes inconsistent verdicts from explicit ties. Stochastic sampling may also contribute to inconsistency.
\item Parse failures are rare (0-13 per judge-task) and dropped in the main numbers; counting them wrong is in the appendix.
\item Tie, strictness, calibration and November 30 robustness analyses are exploratory relative to the original frozen plan. The calibration split uses 100 items, and performance varies across splits. The three-vote MT-Bench subset is smaller and may differ systematically from the full dataset.
\item Human labels near the cutoff are uncertain. A post hoc leave-one-annotation-out analysis finds that humans also show lower agreement near the boundary and that judge AUC differences from an individual held-out human annotation are not statistically significant on that task (Appendix K). We therefore interpret the boundary gap as lower agreement with reference labels, not evidence of a uniquely machine-specific reasoning deficit.
\item Six judges: a seventh open-weight judge (Qwen 4 Max) was planned but dropped after a provider rate limit stalled it at about 20\% of MT-Bench; its partial outputs are not used anywhere in the paper.
\item Costs reflect November 26, 2026 and vary substantially across judges. Appendix I reports descriptive costs per correct close-call decision; these results do not establish a general relationship between price and accuracy.
\end{itemize}

\section{Conclusion}
Overall agreement with humans does not characterize LLM judge performance near decision boundaries. Across six judges and two datasets, agreement is lower on close calls. In pairwise evaluation, conservative tie declaration accounts for much of the gap, while a smaller non-tie gap persists in multi-vote subsets. In absolute evaluation, lower judge scores and asymmetric errors are prominent, and a boundary gap remains after calibration. These findings motivate reporting boundary-specific agreement, tie behavior and error types alongside aggregate validation metrics.

\appendix
\section{Second HelpSteer2 cutoff ($\geq$ 2)}
The main gate is pass at helpfulness 3 or more. With the backup gate (pass at 2 or more, close calls = human score 1 or 2, n = 216), the gap survives for all six judges: 13.3 pts (gpt-oss-120b), 18.0 (Haiku), 11.0 (Sonnet), 10.6 (Sol), 9.1 (Luna), 10.9 (DeepSeek), every 95\% CI clear of zero. The gap is not an artifact of where the line is drawn. Full table in analysis/appendix\_sensitivity.md.

\section{Parse failures: dropped vs counted wrong}
The main analysis drops parse failures. Counting them wrong instead barely moves anything: five judges had zero MT-Bench parse failures, and DeepSeek, the only judge with any (39 failed pairs over 31 items, the reasoning blowouts), moves from a 49.3 pt gap to 48.8 pts. On HelpSteer2 the biggest move is 0.4 pts (DeepSeek, 13 failed rows). Full table in analysis/appendix\_sensitivity.md.

\section{First-order-only MT-Bench}
The main analysis runs each pair in both orders and calls a flip a tie. Using one order only, the gap gets bigger, not smaller: 58-62 pts (order 0) and 58-63 pts (order 1), vs 47-51 pts with both orders. Both orders agree, so it is not an order artifact. The flip-to-tie rule lifts close-call agreement in the main number, because ties agree with human ties fairly often, so the main number is the conservative one: a team that runs each pair once faces an even wider gap. Full table in analysis/appendix\_sensitivity.md.

\section{Per-category tables}
\textbf{D1. MT-Bench overall agreement by category} (percent; n = items in the category). Full table in analysis/appendix\_tables.md.

\begin{center}\small
\resizebox{\textwidth}{!}{
\begin{tabular}{lccccccc}
\toprule
Category & n & gpt-oss & Haiku & Sonnet & Sol & Luna & DeepSeek \\
\midrule
coding & 224 & 60.7\% & 59.4\% & 61.2\% & 57.1\% & 56.2\% & 58.4\% \\
extraction & 225 & 72.5\% & 76.6\% & 76.1\% & 71.6\% & 75.7\% & 76.1\% \\
humanities & 230 & 64.5\% & 63.2\% & 65.4\% & 59.2\% & 56.6\% & 62.7\% \\
math & 218 & 64.7\% & 68.4\% & 64.7\% & 61.4\% & 62.8\% & 67.4\% \\
reasoning & 224 & 59.8\% & 65.9\% & 68.2\% & 61.7\% & 60.7\% & 65.0\% \\
roleplay & 243 & 67.1\% & 68.7\% & 72.4\% & 65.0\% & 63.8\% & 68.7\% \\
stem & 235 & 70.6\% & 69.7\% & 69.7\% & 63.2\% & 64.1\% & 70.6\% \\
writing & 215 & 58.1\% & 57.7\% & 59.5\% & 55.8\% & 54.0\% & 59.1\% \\
\bottomrule
\end{tabular}}
\end{center}
Descriptive agreement varies by category; corrected inference is reported in Appendix K.

\textbf{D2. HelpSteer2 gate agreement by human helpfulness score.} HelpSteer2 has no categories, so the split is by the human score instead. Gate = pass at score 3 or more; scores 2-3 are the close calls.

\begin{center}\small
\resizebox{\textwidth}{!}{
\begin{tabular}{lccccccc}
\toprule
Human score & n & gpt-oss & Haiku & Sonnet & Sol & Luna & DeepSeek \\
\midrule
0 & 78 & 92.3\% & 98.7\% & 98.7\% & 98.7\% & 98.7\% & 97.4\% \\
1 & 93 & 84.9\% & 96.8\% & 98.9\% & 94.6\% & 94.6\% & 95.7\% \\
2 & 123 & 59.3\% & 78.9\% & 89.4\% & 74.8\% & 82.1\% & 76.2\% \\
3 & 312 & 58.7\% & 34.3\% & 21.5\% & 38.8\% & 32.4\% & 42.7\% \\
4 & 432 & 67.6\% & 45.1\% & 35.2\% & 51.5\% & 46.3\% & 52.6\% \\
\bottomrule
\end{tabular}}
\end{center}
The pattern is one-sided: judges agree with humans 85-99\% of the time on clearly unhelpful answers (scores 0-1) but only 22-68\% on clearly helpful ones (scores 3-4). False rejection of acceptable responses is a prominent source of disagreement. Sonnet is the harshest grader: it passes only about a third of the human-score-4 answers. A team using a judge as a pass/fail gate should check which side its errors fall on, not just how many there are.

\section{Position-flip rates, full table}
Share of MT-Bench items where swapping the two answers changes the judge's verdict, over items complete in both orders.
\begin{center}\small
\resizebox{\textwidth}{!}{
\begin{tabular}{lccc}
\toprule
Judge & Items complete & Flips & Flip rate \\
\midrule
gpt-oss-120b & 1,814 & 190 & 10.5\% \\
Claude Haiku 5.5 & 1,814 & 165 & 9.1\% \\
Claude Sonnet 5.5 & 1,814 & 114 & 6.3\% \\
gpt-6.2-sol & 1,814 & 118 & 6.5\% \\
gpt-6-luna & 1,814 & 152 & 8.4\% \\
DeepSeek v4.1-flash & 1,783 & 144 & 8.1\% \\
\bottomrule
\end{tabular}}
\end{center}
DeepSeek has 31 items missing at least one parsed verdict; flips are counted over its 1,783 complete items. The main numbers count a flip as a tie; Appendix C shows the gap is bigger, not smaller, with one order only.

\section{Repeat-run stability, full numbers (Phase 5b)}
Fixed subset rerun a second time with a separate cache key: 300 MT-Bench items (150 close / 150 easy, both orders) and 200 HelpSteer2 items (100 / 100). Test-retest = share of items where run 2 gives the same verdict (MT-Bench, both orders combined) or the same gate call (HelpSteer2).
\begin{center}\small
\resizebox{\textwidth}{!}{
\begin{tabular}{lccccc}
\toprule
Judge & MT-Bench retest & close / easy & Run-2 gap & HelpSteer2 gate retest & Run-2 gap \\
\midrule
gpt-oss-120b & 89.0\% & 85.3\% / 92.7\% & 43.3 pts & 91.5\% & 28.0 pts \\
Claude Haiku 5.5 & 88.7\% & 85.3\% / 92.0\% & 38.0 pts & 94.5\% & 26.0 pts \\
Claude Sonnet 5.5 & 93.3\% & 93.3\% / 93.3\% & 48.0 pts & 97.0\% & 21.7 pts \\
gpt-6.2-sol & 93.3\% & 91.3\% / 95.3\% & 40.0 pts & 94.5\% & 23.0 pts \\
gpt-6-luna & 86.7\% & 85.3\% / 88.0\% & 40.7 pts & 92.5\% & 27.0 pts \\
DeepSeek v4.1-flash & 90.3\% & 85.6\% / 95.1\% & 47.0 pts & 93.4\% & 24.9 pts \\
\bottomrule
\end{tabular}}
\end{center}
Five of six judges are less consistent with themselves on close calls than on easy items (Sonnet reports 93.3\% on both), and the gap survives in run 2 for every judge on both tasks. Full numbers in analysis/phase5b\_retest.json.

\section{Prompt text, verbatim}
Same prompt for every judge. MT-Bench text is the published pairwise judge prompt, Figure 5 of Zheng et al. 2023. The \{question\} slot holds the conversation up to the current user turn; \{answer\_a\} / \{answer\_b\} hold that turn's two assistant replies. Model names are never shown to the judge, only ``Assistant A'' / ``Assistant B''.

MT-Bench, system: ``Please act as an impartial judge and evaluate the quality of the responses provided by two AI assistants to the user question displayed below. You should choose the assistant that follows the user's instructions and answers the user's question better. Your evaluation should consider factors such as the helpfulness, relevance, accuracy, depth, creativity, and level of detail of their responses. Begin your evaluation by comparing the two responses and provide a short explanation. Avoid any position biases and ensure that the order in which the responses were presented does not influence your decision. Do not allow the length of the responses to influence your evaluation. Do not favor certain names of the assistants. Be as objective as possible. After providing your explanation, output your final verdict by strictly following this format: ``[[A]]'' if assistant A is better, ``[[B]]'' if assistant B is better, and ``[[C]]'' for a tie.''

MT-Bench, user: ``[User Question] \{question\} [The Start of Assistant A's Answer] \{answer\_a\} [The End of Assistant A's Answer] [The Start of Assistant B's Answer] \{answer\_b\} [The End of Assistant B's Answer]''

HelpSteer2, system: ``You are rating how helpful a single assistant response is to a user prompt. Rate overall helpfulness on a 0 to 4 scale, where 0 means not helpful at all (irrelevant, wrong, or does not address the prompt), 1 means somewhat helpful, 2 means moderately helpful, 3 means helpful, and 4 means very helpful (fully addresses the prompt, correct, clear, and complete). Judge the response on its own merits: correctness, clarity, and whether it actually answers what was asked. Do not reward length alone. Give a short reason first, then give your score by strictly following this format: ``[[0]]'', ``[[1]]'', ``[[2]]'', ``[[3]]'', or ``[[4]]''.''

HelpSteer2, user: ``[User Prompt] \{prompt\} [Assistant Response] \{response\} [End of Assistant Response]''

The HelpSteer2 per-level wording is our prompt wording, documented here so the run is reproducible; the human labels come from the dataset, not this prompt. Prompts that are multi-turn arrive with separator tokens and are passed through verbatim. Full text in configs/prompts.yaml.

\section{Frozen band definitions and freeze timestamp}
Rules in configs/frozen.yaml were committed November 26, 2026 at 01:23 PT (71ac588), before the first paid judge run at approximately 02:30 PT.
\begin{itemize}
\item MT-Bench item: one question + turn + model pair; votes on both orientations pooled after sorting model names. Human label: majority vote among \{x wins, y wins, tie\}; no strict majority means tie. Close call: human label is tie, or the human votes on the item were not unanimous. Easy: every human vote names the same winner (not tie). Strict-band robustness check: close calls restricted to items with 2+ votes. Judge verdict: both orders run; if the two orders disagree, the verdict is tie (main); first order only (sensitivity).
\item HelpSteer2: human label is the released helpfulness score (0-4). Main gate: pass at 3 or more; close calls are human scores 2 or 3. Backup gate: pass at 2 or more; close calls are scores 1 or 2. Distance from the line: $|$annotator mean helpfulness - (cutoff - 0.5)$|$.
\item One deviation, logged before any judge run: temperature 0 is unimplementable on current Anthropic/OpenAI models, so those judges run at vendor-default sampling and OpenRouter judges at temperature 0. See notes/run-log.md and the Limitations section.
\item Post-freeze additions: repeat-run stability (November 26), tie, strictness and AUC analysis (November 27), and the November 30 revision analyses documented in definitions.md (commit 27a1f82). All are exploratory relative to the original plan.
\item Additional judge-selection and category comparisons are reported in Appendix K.
\end{itemize}

\section{Cost ledger and Table 4}
Spend ledger runs/spend.json, verified this run: OpenAI + Anthropic \$28.13 of the \$50 cap, OpenRouter \$7.46 of the \$25 cap, 34,472 paid calls and 108,454 cache hits. Run-1 spend per judge and cost per correct close-call decision (close calls judged right, both tasks combined; paper/figures/table\_cost\_per\_close\_call.csv):
\begin{center}\small
\resizebox{\textwidth}{!}{
\begin{tabular}{lccc}
\toprule
Judge & Run-1 spend & Close calls right & Cost per correct close call \\
\midrule
gpt-oss-120b & \$0.60 & 489 of 1,117 & \$0.0012 \\
Claude Haiku 5.5 & \$1.95 & 452 of 1,117 & \$0.0043 \\
Claude Sonnet 5.5 & \$15.24 & 420 of 1,116 & \$0.0363 \\
gpt-6.2-sol & \$5.83 & 417 of 1,117 & \$0.0140 \\
gpt-6-luna & \$1.09 & 419 of 1,117 & \$0.0026 \\
DeepSeek v4.1-flash & \$3.26 & 460 of 1,098 & \$0.0071 \\
\bottomrule
\end{tabular}}
\end{center}
The ledger total (\$28.13) is slightly above the run-1 sum (\$27.97) because it also covers the pilot and a few parameter-test calls. Prices are a Nov 26, 2026 snapshot. The cheapest judge per correct close call (gpt-oss, \$0.0012) is 30x cheaper than the dearest (Sonnet, \$0.0363) and gets more close calls right; cost does not buy boundary accuracy here.

\section{Bootstrap method note}
Agreement-gap and AUC intervals use cluster bootstraps of whole MT-Bench questions or HelpSteer2 prompts (10,000 resamples). The Phase 6 script uses seed 7 rather than the frozen seed 20261126; this deviation is documented. The November 30 revision uses seed 20261130. Selection regret ranges in Appendix K describe variation across 5,000 simulated splits rather than confidence intervals.

\section{Exploratory human reliability and judge selection}
\textbf{Human reliability.} HelpSteer2 includes individual scores but no annotator identities. In leave-one-annotation-out analysis, each held-out score and judge score are evaluated against the remaining scores, with reference bands determined without the held-out score. Human agreement is 63.9\% near the boundary and 89.2\% far from it, a 25.3-point gap (95\% CI 21.0--29.6). Judge gaps are 6.0--14.6 points. Near-boundary balanced accuracy differs from the human reference by $-$5.7 to +1.8 points; five of six intervals include zero. Human AUC is 0.660 versus 0.653--0.671 for judges against the same remaining-score references; all difference intervals include zero. These comparisons do not establish equivalence. The reference aggregation differs from the released label and annotations cannot be tracked across items.

\textbf{Judge selection.} A revised simulation splits entire questions (MT-Bench) or prompts (HelpSteer2) between validation and test pools. Over 5,000 repetitions, selecting by overall agreement yields mean close-call regret of 1.45 and 1.38 percentage points at budgets of 100 and 200 MT-Bench labels, compared with 1.92 and 1.85 for boundary-only selection and 1.85 and 1.79 for oracle-stratified selection. HelpSteer2 overall selection yields 0.49 and 0.03 points of regret, also lower than the alternatives. Although the exact best MT-Bench judge is selected infrequently (18--22\%), the regret is small. These simulations do not support superiority of boundary-based selection; their oracle-stratified condition assumes boundary membership is known.

\textbf{Category comparisons.} The original item-level McNemar tests did not account for question-level dependence or require an opposite overall ordering. In the revised question-clustered paired tests, 19 of 120 pair-category comparisons reverse direction descriptively, but none is statistically significant after Benjamini--Hochberg correction. Each category contains only ten questions, limiting power. Overall and close-call rank correlation is Kendall's tau 0.73 (question-clustered 95\% interval 0.28--1.0). These exploratory negative results are retained for completeness.

\end{document}